\documentclass[11pt]{article}
\usepackage[T1]{fontenc}
\usepackage[utf8]{inputenc}
\usepackage{lmodern}
\usepackage[a4paper,margin=1in]{geometry}
\usepackage{amsmath,amssymb}
\usepackage{booktabs}
\usepackage{graphicx}
\usepackage{xcolor}
\usepackage[numbers,sort&compress]{natbib}
\usepackage{tikz}
\usetikzlibrary{positioning,arrows.meta}
\usepackage{caption}
\usepackage[hidelinks]{hyperref}
\usepackage{url}

\newif\iffeatllm
\featllmtrue
\expandafter\def\csname num@auc-cooldown_tomorrow-distill_lrATrest\endcsname{0.665}
\expandafter\def\csname num@auc-cooldown_tomorrow-distill_rfATrest\endcsname{0.658}
\expandafter\def\csname num@auc-cooldown_tomorrow-featllm\endcsname{0.651}
\expandafter\def\csname num@auc-cooldown_tomorrow-featllmATrest\endcsname{0.656}
\expandafter\def\csname num@auc-cooldown_tomorrow-featllmATsub\endcsname{0.659}
\expandafter\def\csname num@auc-cooldown_tomorrow-llm_direct\endcsname{0.707}
\expandafter\def\csname num@auc-cooldown_tomorrow-logregridge\endcsname{0.593}
\expandafter\def\csname num@auc-cooldown_tomorrow-random_forest\endcsname{0.611}
\expandafter\def\csname num@auc-cooldown_tomorrow-tabpfnATsub\endcsname{0.579}
\expandafter\def\csname num@auc-cooldown_tomorrow-tabpfn_v2\endcsname{0.617}
\expandafter\def\csname num@auc-cooldown_tomorrow-tabpfn_v2ATrest\endcsname{0.611}
\expandafter\def\csname num@auc-cooldown_tomorrow-wsp\endcsname{0.613}
\expandafter\def\csname num@auc-cooldown_tomorrow-wspATrest\endcsname{0.622}
\expandafter\def\csname num@auc-cooldown_tomorrow-wspATsub\endcsname{0.606}
\expandafter\def\csname num@auc-cooldown_tomorrow-xgboost\endcsname{0.601}
\expandafter\def\csname num@auc-cooldown_tomorrow_blind-featllm\endcsname{0.578}
\expandafter\def\csname num@auc-cooldown_tomorrow_blind-llm_direct\endcsname{0.555}
\expandafter\def\csname num@auc-cooldown_tomorrow_blind-wsp\endcsname{0.577}
\expandafter\def\csname num@auc-fx_control-distill_lrATrest\endcsname{0.506}
\expandafter\def\csname num@auc-fx_control-distill_rfATrest\endcsname{0.508}
\expandafter\def\csname num@auc-fx_control-featllm\endcsname{0.503}
\expandafter\def\csname num@auc-fx_control-featllmATrest\endcsname{0.508}
\expandafter\def\csname num@auc-fx_control-featllmATsub\endcsname{0.508}
\expandafter\def\csname num@auc-fx_control-llm_direct\endcsname{0.541}
\expandafter\def\csname num@auc-fx_control-logregridge\endcsname{0.498}
\expandafter\def\csname num@auc-fx_control-random_forest\endcsname{0.503}
\expandafter\def\csname num@auc-fx_control-tabpfnATsub\endcsname{0.496}
\expandafter\def\csname num@auc-fx_control-tabpfn_v2\endcsname{0.501}
\expandafter\def\csname num@auc-fx_control-tabpfn_v2ATrest\endcsname{0.504}
\expandafter\def\csname num@auc-fx_control-wsp\endcsname{0.496}
\expandafter\def\csname num@auc-fx_control-wspATrest\endcsname{0.506}
\expandafter\def\csname num@auc-fx_control-wspATsub\endcsname{0.504}
\expandafter\def\csname num@auc-fx_control-xgboost\endcsname{0.503}
\expandafter\def\csname num@auc-fx_control_blind-featllm\endcsname{0.521}
\expandafter\def\csname num@auc-fx_control_blind-llm_direct\endcsname{0.534}
\expandafter\def\csname num@auc-fx_control_blind-wsp\endcsname{0.519}
\expandafter\def\csname num@auc-gust_tomorrow-distill_lrATrest\endcsname{0.756}
\expandafter\def\csname num@auc-gust_tomorrow-distill_rfATrest\endcsname{0.749}
\expandafter\def\csname num@auc-gust_tomorrow-featllm\endcsname{0.709}
\expandafter\def\csname num@auc-gust_tomorrow-featllmATrest\endcsname{0.737}
\expandafter\def\csname num@auc-gust_tomorrow-featllmATsub\endcsname{0.738}
\expandafter\def\csname num@auc-gust_tomorrow-llm_direct\endcsname{0.782}
\expandafter\def\csname num@auc-gust_tomorrow-logregridge\endcsname{0.641}
\expandafter\def\csname num@auc-gust_tomorrow-random_forest\endcsname{0.689}
\expandafter\def\csname num@auc-gust_tomorrow-tabpfnATsub\endcsname{0.738}
\expandafter\def\csname num@auc-gust_tomorrow-tabpfn_v2\endcsname{0.710}
\expandafter\def\csname num@auc-gust_tomorrow-tabpfn_v2ATrest\endcsname{0.737}
\expandafter\def\csname num@auc-gust_tomorrow-wsp\endcsname{0.705}
\expandafter\def\csname num@auc-gust_tomorrow-wspATrest\endcsname{0.716}
\expandafter\def\csname num@auc-gust_tomorrow-wspATsub\endcsname{0.714}
\expandafter\def\csname num@auc-gust_tomorrow-xgboost\endcsname{0.665}
\expandafter\def\csname num@auc-gust_tomorrow_blind-featllm\endcsname{0.677}
\expandafter\def\csname num@auc-gust_tomorrow_blind-llm_direct\endcsname{0.693}
\expandafter\def\csname num@auc-gust_tomorrow_blind-wsp\endcsname{0.662}
\expandafter\def\csname num@auc-hn_popular-distill_lrATrest\endcsname{0.552}
\expandafter\def\csname num@auc-hn_popular-distill_rfATrest\endcsname{0.519}
\expandafter\def\csname num@auc-hn_popular-featllm\endcsname{0.513}
\expandafter\def\csname num@auc-hn_popular-featllmATrest\endcsname{0.503}
\expandafter\def\csname num@auc-hn_popular-featllmATsub\endcsname{0.531}
\expandafter\def\csname num@auc-hn_popular-llm_direct\endcsname{0.524}
\expandafter\def\csname num@auc-hn_popular-logregridge\endcsname{0.523}
\expandafter\def\csname num@auc-hn_popular-random_forest\endcsname{0.513}
\expandafter\def\csname num@auc-hn_popular-tabpfnATsub\endcsname{0.516}
\expandafter\def\csname num@auc-hn_popular-tabpfn_v2\endcsname{0.522}
\expandafter\def\csname num@auc-hn_popular-tabpfn_v2ATrest\endcsname{0.500}
\expandafter\def\csname num@auc-hn_popular-wsp\endcsname{0.527}
\expandafter\def\csname num@auc-hn_popular-wspATrest\endcsname{0.517}
\expandafter\def\csname num@auc-hn_popular-wspATsub\endcsname{0.523}
\expandafter\def\csname num@auc-hn_popular-xgboost\endcsname{0.502}
\expandafter\def\csname num@auc-hn_popular_blind-featllm\endcsname{0.517}
\expandafter\def\csname num@auc-hn_popular_blind-llm_direct\endcsname{0.556}
\expandafter\def\csname num@auc-hn_popular_blind-wsp\endcsname{0.527}
\expandafter\def\csname num@auc-ozone_tomorrow-distill_lrATrest\endcsname{0.946}
\expandafter\def\csname num@auc-ozone_tomorrow-distill_rfATrest\endcsname{0.934}
\expandafter\def\csname num@auc-ozone_tomorrow-featllm\endcsname{0.946}
\expandafter\def\csname num@auc-ozone_tomorrow-featllmATrest\endcsname{0.942}
\expandafter\def\csname num@auc-ozone_tomorrow-featllmATsub\endcsname{0.952}
\expandafter\def\csname num@auc-ozone_tomorrow-llm_direct\endcsname{0.965}
\expandafter\def\csname num@auc-ozone_tomorrow-logregridge\endcsname{0.907}
\expandafter\def\csname num@auc-ozone_tomorrow-random_forest\endcsname{0.919}
\expandafter\def\csname num@auc-ozone_tomorrow-tabpfnATsub\endcsname{0.942}
\expandafter\def\csname num@auc-ozone_tomorrow-tabpfn_v2\endcsname{0.937}
\expandafter\def\csname num@auc-ozone_tomorrow-tabpfn_v2ATrest\endcsname{0.929}
\expandafter\def\csname num@auc-ozone_tomorrow-wsp\endcsname{0.944}
\expandafter\def\csname num@auc-ozone_tomorrow-wspATrest\endcsname{0.935}
\expandafter\def\csname num@auc-ozone_tomorrow-wspATsub\endcsname{0.936}
\expandafter\def\csname num@auc-ozone_tomorrow-xgboost\endcsname{0.910}
\expandafter\def\csname num@auc-ozone_tomorrow_blind-featllm\endcsname{0.929}
\expandafter\def\csname num@auc-ozone_tomorrow_blind-llm_direct\endcsname{0.933}
\expandafter\def\csname num@auc-ozone_tomorrow_blind-wsp\endcsname{0.929}
\expandafter\def\csname num@auc-pm25_tomorrow-distill_lrATrest\endcsname{0.925}
\expandafter\def\csname num@auc-pm25_tomorrow-distill_rfATrest\endcsname{0.925}
\expandafter\def\csname num@auc-pm25_tomorrow-featllm\endcsname{0.927}
\expandafter\def\csname num@auc-pm25_tomorrow-featllmATrest\endcsname{0.929}
\expandafter\def\csname num@auc-pm25_tomorrow-featllmATsub\endcsname{0.931}
\expandafter\def\csname num@auc-pm25_tomorrow-llm_direct\endcsname{0.936}
\expandafter\def\csname num@auc-pm25_tomorrow-logregridge\endcsname{0.891}
\expandafter\def\csname num@auc-pm25_tomorrow-random_forest\endcsname{0.923}
\expandafter\def\csname num@auc-pm25_tomorrow-tabpfnATsub\endcsname{0.928}
\expandafter\def\csname num@auc-pm25_tomorrow-tabpfn_v2\endcsname{0.917}
\expandafter\def\csname num@auc-pm25_tomorrow-tabpfn_v2ATrest\endcsname{0.924}
\expandafter\def\csname num@auc-pm25_tomorrow-wsp\endcsname{0.933}
\expandafter\def\csname num@auc-pm25_tomorrow-wspATrest\endcsname{0.933}
\expandafter\def\csname num@auc-pm25_tomorrow-wspATsub\endcsname{0.934}
\expandafter\def\csname num@auc-pm25_tomorrow-xgboost\endcsname{0.886}
\expandafter\def\csname num@auc-pm25_tomorrow_blind-featllm\endcsname{0.915}
\expandafter\def\csname num@auc-pm25_tomorrow_blind-llm_direct\endcsname{0.927}
\expandafter\def\csname num@auc-pm25_tomorrow_blind-wsp\endcsname{0.875}
\expandafter\def\csname num@auc-quake_felt-distill_lrATrest\endcsname{0.841}
\expandafter\def\csname num@auc-quake_felt-distill_rfATrest\endcsname{0.828}
\expandafter\def\csname num@auc-quake_felt-featllm\endcsname{0.814}
\expandafter\def\csname num@auc-quake_felt-featllmATrest\endcsname{0.814}
\expandafter\def\csname num@auc-quake_felt-featllmATsub\endcsname{0.838}
\expandafter\def\csname num@auc-quake_felt-llm_direct\endcsname{0.919}
\expandafter\def\csname num@auc-quake_felt-logregridge\endcsname{0.761}
\expandafter\def\csname num@auc-quake_felt-random_forest\endcsname{0.804}
\expandafter\def\csname num@auc-quake_felt-tabpfnATsub\endcsname{0.813}
\expandafter\def\csname num@auc-quake_felt-tabpfn_v2\endcsname{0.802}
\expandafter\def\csname num@auc-quake_felt-tabpfn_v2ATrest\endcsname{0.799}
\expandafter\def\csname num@auc-quake_felt-wsp\endcsname{0.865}
\expandafter\def\csname num@auc-quake_felt-wspATrest\endcsname{0.863}
\expandafter\def\csname num@auc-quake_felt-wspATsub\endcsname{0.888}
\expandafter\def\csname num@auc-quake_felt-xgboost\endcsname{0.764}
\expandafter\def\csname num@auc-quake_felt_blind-featllm\endcsname{0.793}
\expandafter\def\csname num@auc-quake_felt_blind-llm_direct\endcsname{0.829}
\expandafter\def\csname num@auc-quake_felt_blind-wsp\endcsname{0.724}
\expandafter\def\csname num@auc-rain_tomorrow-distill_lrATrest\endcsname{0.801}
\expandafter\def\csname num@auc-rain_tomorrow-distill_rfATrest\endcsname{0.789}
\expandafter\def\csname num@auc-rain_tomorrow-featllm\endcsname{0.793}
\expandafter\def\csname num@auc-rain_tomorrow-featllmATrest\endcsname{0.793}
\expandafter\def\csname num@auc-rain_tomorrow-featllmATsub\endcsname{0.815}
\expandafter\def\csname num@auc-rain_tomorrow-llm_direct\endcsname{0.838}
\expandafter\def\csname num@auc-rain_tomorrow-logregridge\endcsname{0.732}
\expandafter\def\csname num@auc-rain_tomorrow-random_forest\endcsname{0.769}
\expandafter\def\csname num@auc-rain_tomorrow-tabpfnATsub\endcsname{0.785}
\expandafter\def\csname num@auc-rain_tomorrow-tabpfn_v2\endcsname{0.771}
\expandafter\def\csname num@auc-rain_tomorrow-tabpfn_v2ATrest\endcsname{0.762}
\expandafter\def\csname num@auc-rain_tomorrow-wsp\endcsname{0.766}
\expandafter\def\csname num@auc-rain_tomorrow-wspATrest\endcsname{0.757}
\expandafter\def\csname num@auc-rain_tomorrow-wspATsub\endcsname{0.776}
\expandafter\def\csname num@auc-rain_tomorrow-xgboost\endcsname{0.711}
\expandafter\def\csname num@auc-rain_tomorrow_blind-featllm\endcsname{0.768}
\expandafter\def\csname num@auc-rain_tomorrow_blind-llm_direct\endcsname{0.788}
\expandafter\def\csname num@auc-rain_tomorrow_blind-wsp\endcsname{0.757}
\expandafter\def\csname num@auc-river_tomorrow-distill_lrATrest\endcsname{0.658}
\expandafter\def\csname num@auc-river_tomorrow-distill_rfATrest\endcsname{0.768}
\expandafter\def\csname num@auc-river_tomorrow-featllm\endcsname{0.745}
\expandafter\def\csname num@auc-river_tomorrow-featllmATrest\endcsname{0.734}
\expandafter\def\csname num@auc-river_tomorrow-featllmATsub\endcsname{0.720}
\expandafter\def\csname num@auc-river_tomorrow-llm_direct\endcsname{0.822}
\expandafter\def\csname num@auc-river_tomorrow-logregridge\endcsname{0.563}
\expandafter\def\csname num@auc-river_tomorrow-random_forest\endcsname{0.703}
\expandafter\def\csname num@auc-river_tomorrow-tabpfnATsub\endcsname{0.610}
\expandafter\def\csname num@auc-river_tomorrow-tabpfn_v2\endcsname{0.639}
\expandafter\def\csname num@auc-river_tomorrow-tabpfn_v2ATrest\endcsname{0.620}
\expandafter\def\csname num@auc-river_tomorrow-wsp\endcsname{0.761}
\expandafter\def\csname num@auc-river_tomorrow-wspATrest\endcsname{0.745}
\expandafter\def\csname num@auc-river_tomorrow-wspATsub\endcsname{0.731}
\expandafter\def\csname num@auc-river_tomorrow-xgboost\endcsname{0.658}
\expandafter\def\csname num@auc-river_tomorrow_blind-featllm\endcsname{0.682}
\expandafter\def\csname num@auc-river_tomorrow_blind-llm_direct\endcsname{0.704}
\expandafter\def\csname num@auc-river_tomorrow_blind-wsp\endcsname{0.652}
\expandafter\def\csname num@auc-waves_tomorrow-distill_lrATrest\endcsname{0.937}
\expandafter\def\csname num@auc-waves_tomorrow-distill_rfATrest\endcsname{0.921}
\expandafter\def\csname num@auc-waves_tomorrow-featllm\endcsname{0.913}
\expandafter\def\csname num@auc-waves_tomorrow-featllmATrest\endcsname{0.922}
\expandafter\def\csname num@auc-waves_tomorrow-featllmATsub\endcsname{0.929}
\expandafter\def\csname num@auc-waves_tomorrow-llm_direct\endcsname{0.941}
\expandafter\def\csname num@auc-waves_tomorrow-logregridge\endcsname{0.905}
\expandafter\def\csname num@auc-waves_tomorrow-random_forest\endcsname{0.905}
\expandafter\def\csname num@auc-waves_tomorrow-tabpfnATsub\endcsname{0.919}
\expandafter\def\csname num@auc-waves_tomorrow-tabpfn_v2\endcsname{0.910}
\expandafter\def\csname num@auc-waves_tomorrow-tabpfn_v2ATrest\endcsname{0.918}
\expandafter\def\csname num@auc-waves_tomorrow-wsp\endcsname{0.932}
\expandafter\def\csname num@auc-waves_tomorrow-wspATrest\endcsname{0.937}
\expandafter\def\csname num@auc-waves_tomorrow-wspATsub\endcsname{0.937}
\expandafter\def\csname num@auc-waves_tomorrow-xgboost\endcsname{0.862}
\expandafter\def\csname num@auc-waves_tomorrow_blind-featllm\endcsname{0.917}
\expandafter\def\csname num@auc-waves_tomorrow_blind-llm_direct\endcsname{0.915}
\expandafter\def\csname num@auc-waves_tomorrow_blind-wsp\endcsname{0.924}
\expandafter\def\csname num@ctrl-direct-max\endcsname{0.585}
\expandafter\def\csname num@ctrl-direct-min\endcsname{0.515}
\expandafter\def\csname num@ctrl-featllm\endcsname{0.503}
\expandafter\def\csname num@ctrl-featllm-blind\endcsname{0.521}
\expandafter\def\csname num@ctrl-llmdirect\endcsname{0.541}
\expandafter\def\csname num@ctrl-llmdirect-blind\endcsname{0.534}
\expandafter\def\csname num@ctrl-randomforest\endcsname{0.503}
\expandafter\def\csname num@ctrl-tabpfnATsub\endcsname{0.496}
\expandafter\def\csname num@ctrl-tabpfnATsub-blind\endcsname{0.531}
\expandafter\def\csname num@ctrl-tabpfnv2\endcsname{0.501}
\expandafter\def\csname num@ctrl-wsp\endcsname{0.496}
\expandafter\def\csname num@ctrl-wsp-blind\endcsname{0.519}
\expandafter\def\csname num@ctrl-wspATsub\endcsname{0.504}
\expandafter\def\csname num@direct-cost-mean\endcsname{0.27}
\expandafter\def\csname num@direct-cost-per1k\endcsname{1.37}
\expandafter\def\csname num@direct-cost-total\endcsname{16.45}
\expandafter\def\csname num@direct-featllm-absmean\endcsname{0.036}
\expandafter\def\csname num@direct-featllm-cooldown_tomorrow\endcsname{+0.048}
\expandafter\def\csname num@direct-featllm-gust_tomorrow\endcsname{+0.044}
\expandafter\def\csname num@direct-featllm-hi\endcsname{+0.059}
\expandafter\def\csname num@direct-featllm-hn_popular\endcsname{$-$0.007}
\expandafter\def\csname num@direct-featllm-lo\endcsname{+0.015}
\expandafter\def\csname num@direct-featllm-mean\endcsname{+0.036}
\expandafter\def\csname num@direct-featllm-median\endcsname{+0.023}
\expandafter\def\csname num@direct-featllm-ozone_tomorrow\endcsname{+0.014}
\expandafter\def\csname num@direct-featllm-p\endcsname{0.012}
\expandafter\def\csname num@direct-featllm-pholm\endcsname{0.117}
\expandafter\def\csname num@direct-featllm-pm25_tomorrow\endcsname{+0.005}
\expandafter\def\csname num@direct-featllm-quake_felt\endcsname{+0.081}
\expandafter\def\csname num@direct-featllm-rain_tomorrow\endcsname{+0.023}
\expandafter\def\csname num@direct-featllm-river_tomorrow\endcsname{+0.102}
\expandafter\def\csname num@direct-featllm-waves_tomorrow\endcsname{+0.013}
\expandafter\def\csname num@direct-featllm-wins\endcsname{8/9}
\expandafter\def\csname num@direct-named-blind-absmean\endcsname{0.059}
\expandafter\def\csname num@direct-named-blind-cooldown_tomorrow\endcsname{+0.152}
\expandafter\def\csname num@direct-named-blind-gust_tomorrow\endcsname{+0.089}
\expandafter\def\csname num@direct-named-blind-hi\endcsname{+0.094}
\expandafter\def\csname num@direct-named-blind-hn_popular\endcsname{$-$0.032}
\expandafter\def\csname num@direct-named-blind-lo\endcsname{+0.024}
\expandafter\def\csname num@direct-named-blind-mean\endcsname{+0.059}
\expandafter\def\csname num@direct-named-blind-median\endcsname{+0.050}
\expandafter\def\csname num@direct-named-blind-ozone_tomorrow\endcsname{+0.032}
\expandafter\def\csname num@direct-named-blind-p\endcsname{0.027}
\expandafter\def\csname num@direct-named-blind-pholm\endcsname{0.191}
\expandafter\def\csname num@direct-named-blind-pm25_tomorrow\endcsname{+0.010}
\expandafter\def\csname num@direct-named-blind-quake_felt\endcsname{+0.090}
\expandafter\def\csname num@direct-named-blind-rain_tomorrow\endcsname{+0.050}
\expandafter\def\csname num@direct-named-blind-river_tomorrow\endcsname{+0.118}
\expandafter\def\csname num@direct-named-blind-waves_tomorrow\endcsname{+0.026}
\expandafter\def\csname num@direct-named-blind-wins\endcsname{8/9}
\expandafter\def\csname num@direct-tabpfn-absmean\endcsname{0.067}
\expandafter\def\csname num@direct-tabpfn-cooldown_tomorrow\endcsname{+0.127}
\expandafter\def\csname num@direct-tabpfn-gust_tomorrow\endcsname{+0.044}
\expandafter\def\csname num@direct-tabpfn-hi\endcsname{+0.113}
\expandafter\def\csname num@direct-tabpfn-hn_popular\endcsname{+0.007}
\expandafter\def\csname num@direct-tabpfn-lo\endcsname{+0.029}
\expandafter\def\csname num@direct-tabpfn-mean\endcsname{+0.067}
\expandafter\def\csname num@direct-tabpfn-median\endcsname{+0.044}
\expandafter\def\csname num@direct-tabpfn-ozone_tomorrow\endcsname{+0.024}
\expandafter\def\csname num@direct-tabpfn-p\endcsname{0.004}
\expandafter\def\csname num@direct-tabpfn-pholm\endcsname{0.055}
\expandafter\def\csname num@direct-tabpfn-pm25_tomorrow\endcsname{+0.009}
\expandafter\def\csname num@direct-tabpfn-quake_felt\endcsname{+0.106}
\expandafter\def\csname num@direct-tabpfn-rain_tomorrow\endcsname{+0.053}
\expandafter\def\csname num@direct-tabpfn-river_tomorrow\endcsname{+0.212}
\expandafter\def\csname num@direct-tabpfn-waves_tomorrow\endcsname{+0.023}
\expandafter\def\csname num@direct-tabpfn-wins\endcsname{9/9}
\expandafter\def\csname num@direct-wsp-absmean\endcsname{0.043}
\expandafter\def\csname num@direct-wsp-cooldown_tomorrow\endcsname{+0.101}
\expandafter\def\csname num@direct-wsp-gust_tomorrow\endcsname{+0.068}
\expandafter\def\csname num@direct-wsp-hi\endcsname{+0.067}
\expandafter\def\csname num@direct-wsp-hn_popular\endcsname{0.000}
\expandafter\def\csname num@direct-wsp-lo\endcsname{+0.020}
\expandafter\def\csname num@direct-wsp-mean\endcsname{+0.043}
\expandafter\def\csname num@direct-wsp-median\endcsname{+0.031}
\expandafter\def\csname num@direct-wsp-ozone_tomorrow\endcsname{+0.029}
\expandafter\def\csname num@direct-wsp-p\endcsname{0.004}
\expandafter\def\csname num@direct-wsp-pholm\endcsname{0.055}
\expandafter\def\csname num@direct-wsp-pm25_tomorrow\endcsname{+0.002}
\expandafter\def\csname num@direct-wsp-quake_felt\endcsname{+0.031}
\expandafter\def\csname num@direct-wsp-rain_tomorrow\endcsname{+0.062}
\expandafter\def\csname num@direct-wsp-river_tomorrow\endcsname{+0.091}
\expandafter\def\csname num@direct-wsp-waves_tomorrow\endcsname{+0.005}
\expandafter\def\csname num@direct-wsp-wins\endcsname{9/9}
\expandafter\def\csname num@directblind-tabpfnblind-absmean\endcsname{0.002}
\expandafter\def\csname num@directblind-tabpfnblind-cooldown_tomorrow\endcsname{$-$0.010}
\expandafter\def\csname num@directblind-tabpfnblind-gust_tomorrow\endcsname{$-$0.038}
\expandafter\def\csname num@directblind-tabpfnblind-hi\endcsname{+0.010}
\expandafter\def\csname num@directblind-tabpfnblind-hn_popular\endcsname{+0.032}
\expandafter\def\csname num@directblind-tabpfnblind-lo\endcsname{$-$0.015}
\expandafter\def\csname num@directblind-tabpfnblind-mean\endcsname{$-$0.002}
\expandafter\def\csname num@directblind-tabpfnblind-median\endcsname{+0.002}
\expandafter\def\csname num@directblind-tabpfnblind-ozone_tomorrow\endcsname{$-$0.016}
\expandafter\def\csname num@directblind-tabpfnblind-p\endcsname{0.734}
\expandafter\def\csname num@directblind-tabpfnblind-pholm\endcsname{1.000}
\expandafter\def\csname num@directblind-tabpfnblind-pm25_tomorrow\endcsname{+0.007}
\expandafter\def\csname num@directblind-tabpfnblind-quake_felt\endcsname{+0.013}
\expandafter\def\csname num@directblind-tabpfnblind-rain_tomorrow\endcsname{+0.002}
\expandafter\def\csname num@directblind-tabpfnblind-river_tomorrow\endcsname{$-$0.015}
\expandafter\def\csname num@directblind-tabpfnblind-waves_tomorrow\endcsname{+0.003}
\expandafter\def\csname num@directblind-tabpfnblind-wins\endcsname{5/9}
\expandafter\def\csname num@distill-featllm-absmean\endcsname{0.006}
\expandafter\def\csname num@distill-featllm-cooldown_tomorrow\endcsname{+0.010}
\expandafter\def\csname num@distill-featllm-gust_tomorrow\endcsname{+0.020}
\expandafter\def\csname num@distill-featllm-hi\endcsname{+0.024}
\expandafter\def\csname num@distill-featllm-hn_popular\endcsname{+0.049}
\expandafter\def\csname num@distill-featllm-lo\endcsname{$-$0.018}
\expandafter\def\csname num@distill-featllm-mean\endcsname{+0.006}
\expandafter\def\csname num@distill-featllm-median\endcsname{+0.010}
\expandafter\def\csname num@distill-featllm-ozone_tomorrow\endcsname{+0.004}
\expandafter\def\csname num@distill-featllm-p\endcsname{0.203}
\expandafter\def\csname num@distill-featllm-pholm\endcsname{0.812}
\expandafter\def\csname num@distill-featllm-pm25_tomorrow\endcsname{$-$0.004}
\expandafter\def\csname num@distill-featllm-quake_felt\endcsname{+0.027}
\expandafter\def\csname num@distill-featllm-rain_tomorrow\endcsname{+0.008}
\expandafter\def\csname num@distill-featllm-river_tomorrow\endcsname{$-$0.077}
\expandafter\def\csname num@distill-featllm-waves_tomorrow\endcsname{+0.015}
\expandafter\def\csname num@distill-featllm-wins\endcsname{7/9}
\expandafter\def\csname num@distill-tabpfn-absmean\endcsname{0.031}
\expandafter\def\csname num@distill-tabpfn-cooldown_tomorrow\endcsname{+0.054}
\expandafter\def\csname num@distill-tabpfn-gust_tomorrow\endcsname{+0.020}
\expandafter\def\csname num@distill-tabpfn-hi\endcsname{+0.042}
\expandafter\def\csname num@distill-tabpfn-hn_popular\endcsname{+0.052}
\expandafter\def\csname num@distill-tabpfn-lo\endcsname{+0.020}
\expandafter\def\csname num@distill-tabpfn-mean\endcsname{+0.031}
\expandafter\def\csname num@distill-tabpfn-median\endcsname{+0.038}
\expandafter\def\csname num@distill-tabpfn-ozone_tomorrow\endcsname{+0.016}
\expandafter\def\csname num@distill-tabpfn-p\endcsname{0.004}
\expandafter\def\csname num@distill-tabpfn-pholm\endcsname{0.055}
\expandafter\def\csname num@distill-tabpfn-pm25_tomorrow\endcsname{+0.001}
\expandafter\def\csname num@distill-tabpfn-quake_felt\endcsname{+0.042}
\expandafter\def\csname num@distill-tabpfn-rain_tomorrow\endcsname{+0.039}
\expandafter\def\csname num@distill-tabpfn-river_tomorrow\endcsname{+0.038}
\expandafter\def\csname num@distill-tabpfn-waves_tomorrow\endcsname{+0.019}
\expandafter\def\csname num@distill-tabpfn-wins\endcsname{9/9}
\expandafter\def\csname num@distill-wsp-absmean\endcsname{0.006}
\expandafter\def\csname num@distill-wsp-cooldown_tomorrow\endcsname{+0.043}
\expandafter\def\csname num@distill-wsp-gust_tomorrow\endcsname{+0.041}
\expandafter\def\csname num@distill-wsp-hi\endcsname{+0.030}
\expandafter\def\csname num@distill-wsp-hn_popular\endcsname{+0.035}
\expandafter\def\csname num@distill-wsp-lo\endcsname{$-$0.022}
\expandafter\def\csname num@distill-wsp-mean\endcsname{+0.006}
\expandafter\def\csname num@distill-wsp-median\endcsname{+0.010}
\expandafter\def\csname num@distill-wsp-ozone_tomorrow\endcsname{+0.010}
\expandafter\def\csname num@distill-wsp-p\endcsname{0.496}
\expandafter\def\csname num@distill-wsp-pholm\endcsname{1.000}
\expandafter\def\csname num@distill-wsp-pm25_tomorrow\endcsname{$-$0.008}
\expandafter\def\csname num@distill-wsp-quake_felt\endcsname{$-$0.021}
\expandafter\def\csname num@distill-wsp-rain_tomorrow\endcsname{+0.045}
\expandafter\def\csname num@distill-wsp-river_tomorrow\endcsname{$-$0.088}
\expandafter\def\csname num@distill-wsp-waves_tomorrow\endcsname{0.000}
\expandafter\def\csname num@distill-wsp-wins\endcsname{5/9}
\expandafter\def\csname num@featllm-cost-mean\endcsname{0.17}
\expandafter\def\csname num@featllm-cost-total\endcsname{16.80}
\expandafter\def\csname num@featllm-named-blind-absmean\endcsname{0.026}
\expandafter\def\csname num@featllm-named-blind-cooldown_tomorrow\endcsname{+0.073}
\expandafter\def\csname num@featllm-named-blind-gust_tomorrow\endcsname{+0.032}
\expandafter\def\csname num@featllm-named-blind-hi\endcsname{+0.043}
\expandafter\def\csname num@featllm-named-blind-hn_popular\endcsname{$-$0.004}
\expandafter\def\csname num@featllm-named-blind-lo\endcsname{+0.011}
\expandafter\def\csname num@featllm-named-blind-mean\endcsname{+0.026}
\expandafter\def\csname num@featllm-named-blind-median\endcsname{+0.022}
\expandafter\def\csname num@featllm-named-blind-ozone_tomorrow\endcsname{+0.017}
\expandafter\def\csname num@featllm-named-blind-p\endcsname{0.020}
\expandafter\def\csname num@featllm-named-blind-pholm\endcsname{0.156}
\expandafter\def\csname num@featllm-named-blind-pm25_tomorrow\endcsname{+0.012}
\expandafter\def\csname num@featllm-named-blind-quake_felt\endcsname{+0.022}
\expandafter\def\csname num@featllm-named-blind-rain_tomorrow\endcsname{+0.025}
\expandafter\def\csname num@featllm-named-blind-river_tomorrow\endcsname{+0.063}
\expandafter\def\csname num@featllm-named-blind-waves_tomorrow\endcsname{$-$0.004}
\expandafter\def\csname num@featllm-named-blind-wins\endcsname{7/9}
\expandafter\def\csname num@featllm-tabpfn-absmean\endcsname{0.020}
\expandafter\def\csname num@featllm-tabpfn-cooldown_tomorrow\endcsname{+0.033}
\expandafter\def\csname num@featllm-tabpfn-gust_tomorrow\endcsname{$-$0.002}
\expandafter\def\csname num@featllm-tabpfn-hi\endcsname{+0.044}
\expandafter\def\csname num@featllm-tabpfn-hn_popular\endcsname{$-$0.009}
\expandafter\def\csname num@featllm-tabpfn-lo\endcsname{+0.004}
\expandafter\def\csname num@featllm-tabpfn-mean\endcsname{+0.020}
\expandafter\def\csname num@featllm-tabpfn-median\endcsname{+0.009}
\expandafter\def\csname num@featllm-tabpfn-ozone_tomorrow\endcsname{+0.009}
\expandafter\def\csname num@featllm-tabpfn-p\endcsname{0.055}
\expandafter\def\csname num@featllm-tabpfn-pholm\endcsname{0.328}
\expandafter\def\csname num@featllm-tabpfn-pm25_tomorrow\endcsname{+0.009}
\expandafter\def\csname num@featllm-tabpfn-quake_felt\endcsname{+0.013}
\expandafter\def\csname num@featllm-tabpfn-rain_tomorrow\endcsname{+0.022}
\expandafter\def\csname num@featllm-tabpfn-river_tomorrow\endcsname{+0.106}
\expandafter\def\csname num@featllm-tabpfn-waves_tomorrow\endcsname{+0.003}
\expandafter\def\csname num@featllm-tabpfn-wins\endcsname{7/9}
\expandafter\def\csname num@featllm-wsp-absmean\endcsname{0.004}
\expandafter\def\csname num@featllm-wsp-cooldown_tomorrow\endcsname{+0.038}
\expandafter\def\csname num@featllm-wsp-gust_tomorrow\endcsname{+0.004}
\expandafter\def\csname num@featllm-wsp-hi\endcsname{+0.012}
\expandafter\def\csname num@featllm-wsp-hn_popular\endcsname{$-$0.014}
\expandafter\def\csname num@featllm-wsp-lo\endcsname{$-$0.020}
\expandafter\def\csname num@featllm-wsp-mean\endcsname{$-$0.004}
\expandafter\def\csname num@featllm-wsp-median\endcsname{$-$0.006}
\expandafter\def\csname num@featllm-wsp-ozone_tomorrow\endcsname{+0.001}
\expandafter\def\csname num@featllm-wsp-p\endcsname{0.652}
\expandafter\def\csname num@featllm-wsp-pholm\endcsname{1.000}
\expandafter\def\csname num@featllm-wsp-pm25_tomorrow\endcsname{$-$0.006}
\expandafter\def\csname num@featllm-wsp-quake_felt\endcsname{$-$0.050}
\expandafter\def\csname num@featllm-wsp-rain_tomorrow\endcsname{+0.027}
\expandafter\def\csname num@featllm-wsp-river_tomorrow\endcsname{$-$0.016}
\expandafter\def\csname num@featllm-wsp-waves_tomorrow\endcsname{$-$0.019}
\expandafter\def\csname num@featllm-wsp-wins\endcsname{4/9}
\expandafter\def\csname num@holm-floor\endcsname{0.055}
\expandafter\def\csname num@mean-distill_lrATrest\endcsname{0.787}
\expandafter\def\csname num@mean-distill_rfATrest\endcsname{0.788}
\expandafter\def\csname num@mean-featllm\endcsname{0.779}
\expandafter\def\csname num@mean-featllmATrest\endcsname{0.781}
\expandafter\def\csname num@mean-featllmATsub\endcsname{0.790}
\expandafter\def\csname num@mean-featllm_blind\endcsname{0.753}
\expandafter\def\csname num@mean-llm_direct\endcsname{0.826}
\expandafter\def\csname num@mean-llm_direct_blind\endcsname{0.767}
\expandafter\def\csname num@mean-logregridge\endcsname{0.724}
\expandafter\def\csname num@mean-random_forest\endcsname{0.760}
\expandafter\def\csname num@mean-tabpfnATsub\endcsname{0.759}
\expandafter\def\csname num@mean-tabpfn_v2\endcsname{0.758}
\expandafter\def\csname num@mean-tabpfn_v2ATrest\endcsname{0.756}
\expandafter\def\csname num@mean-wsp\endcsname{0.783}
\expandafter\def\csname num@mean-wspATrest\endcsname{0.781}
\expandafter\def\csname num@mean-wspATsub\endcsname{0.783}
\expandafter\def\csname num@mean-wsp_blind\endcsname{0.736}
\expandafter\def\csname num@mean-xgboost\endcsname{0.729}
\expandafter\def\csname num@n-brews\endcsname{100}
\expandafter\def\csname num@n-comparisons\endcsname{14}
\expandafter\def\csname num@n-direct\endcsname{60}
\expandafter\def\csname num@n-featllm\endcsname{100}
\expandafter\def\csname num@n-superseded-brews\endcsname{3}
\expandafter\def\csname num@n-superseded-direct\endcsname{2}
\expandafter\def\csname num@n-tasks\endcsname{9}
\expandafter\def\csname num@pilot-blood-anon-tabpfn\endcsname{0.686}
\expandafter\def\csname num@pilot-blood-anon-wsp\endcsname{0.661}
\expandafter\def\csname num@pilot-blood-blind-tabpfn\endcsname{0.678}
\expandafter\def\csname num@pilot-blood-blind-wsp\endcsname{0.695}
\expandafter\def\csname num@pilot-blood-tabpfn\endcsname{0.686}
\expandafter\def\csname num@pilot-blood-wsp\endcsname{0.703}
\expandafter\def\csname num@pilot-credit_g-anon-tabpfn\endcsname{0.667}
\expandafter\def\csname num@pilot-credit_g-anon-wsp\endcsname{0.733}
\expandafter\def\csname num@pilot-credit_g-blind-tabpfn\endcsname{0.665}
\expandafter\def\csname num@pilot-credit_g-blind-wsp\endcsname{0.691}
\expandafter\def\csname num@pilot-credit_g-tabpfn\endcsname{0.659}
\expandafter\def\csname num@pilot-credit_g-wsp\endcsname{0.772}
\expandafter\def\csname num@pilot-pima-anon-tabpfn\endcsname{0.812}
\expandafter\def\csname num@pilot-pima-anon-wsp\endcsname{0.833}
\expandafter\def\csname num@pilot-pima-blind-tabpfn\endcsname{0.813}
\expandafter\def\csname num@pilot-pima-blind-wsp\endcsname{0.789}
\expandafter\def\csname num@pilot-pima-tabpfn\endcsname{0.814}
\expandafter\def\csname num@pilot-pima-wsp\endcsname{0.836}
\expandafter\def\csname num@rows-cooldown_tomorrow\endcsname{4,228}
\expandafter\def\csname num@rows-fx_control\endcsname{2,592}
\expandafter\def\csname num@rows-gust_tomorrow\endcsname{4,228}
\expandafter\def\csname num@rows-hn_popular\endcsname{4,500}
\expandafter\def\csname num@rows-ozone_tomorrow\endcsname{4,256}
\expandafter\def\csname num@rows-pm25_tomorrow\endcsname{4,256}
\expandafter\def\csname num@rows-quake_felt\endcsname{4,500}
\expandafter\def\csname num@rows-rain_tomorrow\endcsname{4,228}
\expandafter\def\csname num@rows-river_tomorrow\endcsname{2,204}
\expandafter\def\csname num@rows-waves_tomorrow\endcsname{3,624}
\expandafter\def\csname num@wilcoxon-pmin\endcsname{0.0039}
\expandafter\def\csname num@wsp-cost-mean\endcsname{0.38}
\expandafter\def\csname num@wsp-cost-total\endcsname{37.71}
\expandafter\def\csname num@wsp-hidden-layers-one\endcsname{76}
\expandafter\def\csname num@wsp-hidden-units-median\endcsname{6}
\expandafter\def\csname num@wsp-minutes-mean\endcsname{1.2}
\expandafter\def\csname num@wsp-named-blind-absmean\endcsname{0.046}
\expandafter\def\csname num@wsp-named-blind-cooldown_tomorrow\endcsname{+0.035}
\expandafter\def\csname num@wsp-named-blind-gust_tomorrow\endcsname{+0.043}
\expandafter\def\csname num@wsp-named-blind-hi\endcsname{+0.079}
\expandafter\def\csname num@wsp-named-blind-hn_popular\endcsname{0.000}
\expandafter\def\csname num@wsp-named-blind-lo\endcsname{+0.019}
\expandafter\def\csname num@wsp-named-blind-mean\endcsname{+0.046}
\expandafter\def\csname num@wsp-named-blind-median\endcsname{+0.035}
\expandafter\def\csname num@wsp-named-blind-ozone_tomorrow\endcsname{+0.015}
\expandafter\def\csname num@wsp-named-blind-p\endcsname{0.008}
\expandafter\def\csname num@wsp-named-blind-pholm\endcsname{0.086}
\expandafter\def\csname num@wsp-named-blind-pm25_tomorrow\endcsname{+0.059}
\expandafter\def\csname num@wsp-named-blind-quake_felt\endcsname{+0.140}
\expandafter\def\csname num@wsp-named-blind-rain_tomorrow\endcsname{+0.009}
\expandafter\def\csname num@wsp-named-blind-river_tomorrow\endcsname{+0.109}
\expandafter\def\csname num@wsp-named-blind-waves_tomorrow\endcsname{+0.007}
\expandafter\def\csname num@wsp-named-blind-wins\endcsname{8/9}
\expandafter\def\csname num@wsp-params-max\endcsname{3160}
\expandafter\def\csname num@wsp-params-median\endcsname{82}
\expandafter\def\csname num@wsp-rf-absmean\endcsname{0.023}
\expandafter\def\csname num@wsp-rf-cooldown_tomorrow\endcsname{+0.001}
\expandafter\def\csname num@wsp-rf-gust_tomorrow\endcsname{+0.016}
\expandafter\def\csname num@wsp-rf-hi\endcsname{+0.038}
\expandafter\def\csname num@wsp-rf-hn_popular\endcsname{+0.014}
\expandafter\def\csname num@wsp-rf-lo\endcsname{+0.010}
\expandafter\def\csname num@wsp-rf-mean\endcsname{+0.023}
\expandafter\def\csname num@wsp-rf-median\endcsname{+0.016}
\expandafter\def\csname num@wsp-rf-ozone_tomorrow\endcsname{+0.025}
\expandafter\def\csname num@wsp-rf-p\endcsname{0.012}
\expandafter\def\csname num@wsp-rf-pholm\endcsname{0.117}
\expandafter\def\csname num@wsp-rf-pm25_tomorrow\endcsname{+0.010}
\expandafter\def\csname num@wsp-rf-quake_felt\endcsname{+0.061}
\expandafter\def\csname num@wsp-rf-rain_tomorrow\endcsname{$-$0.003}
\expandafter\def\csname num@wsp-rf-river_tomorrow\endcsname{+0.058}
\expandafter\def\csname num@wsp-rf-waves_tomorrow\endcsname{+0.026}
\expandafter\def\csname num@wsp-rf-wins\endcsname{8/9}
\expandafter\def\csname num@wsp-tabpfn-absmean\endcsname{0.024}
\expandafter\def\csname num@wsp-tabpfn-cooldown_tomorrow\endcsname{$-$0.005}
\expandafter\def\csname num@wsp-tabpfn-gust_tomorrow\endcsname{$-$0.005}
\expandafter\def\csname num@wsp-tabpfn-hi\endcsname{+0.054}
\expandafter\def\csname num@wsp-tabpfn-hn_popular\endcsname{+0.004}
\expandafter\def\csname num@wsp-tabpfn-lo\endcsname{+0.002}
\expandafter\def\csname num@wsp-tabpfn-mean\endcsname{+0.024}
\expandafter\def\csname num@wsp-tabpfn-median\endcsname{+0.007}
\expandafter\def\csname num@wsp-tabpfn-ozone_tomorrow\endcsname{+0.007}
\expandafter\def\csname num@wsp-tabpfn-p\endcsname{0.129}
\expandafter\def\csname num@wsp-tabpfn-pholm\endcsname{0.645}
\expandafter\def\csname num@wsp-tabpfn-pm25_tomorrow\endcsname{+0.016}
\expandafter\def\csname num@wsp-tabpfn-quake_felt\endcsname{+0.063}
\expandafter\def\csname num@wsp-tabpfn-rain_tomorrow\endcsname{$-$0.005}
\expandafter\def\csname num@wsp-tabpfn-river_tomorrow\endcsname{+0.123}
\expandafter\def\csname num@wsp-tabpfn-waves_tomorrow\endcsname{+0.021}
\expandafter\def\csname num@wsp-tabpfn-wins\endcsname{6/9}
\expandafter\def\csname num@wsp-tries-mean\endcsname{1.5}

\makeatletter
\newcommand{\num}[1]{\@ifundefined{num@#1}{\textcolor{red}{\textbf{??#1}}\PackageWarning{numbers}{Undefined number #1}}{\csname num@#1\endcsname}}
\makeatother
\newcommand{\task}[1]{\texttt{#1}}

\title{Knowledge or Memorisation? Weight-Space Programming\\on Post-Cutoff Tabular Data}
\author{Luis Sobrecueva Men\'endez\\Independent researcher, Spain\\\texttt{luis@sobrecueva.com}}
\date{}

\begin{document}
\maketitle

\begin{abstract}
In weight-space programming (WSP), a large language model (LLM) writes the weights of a small neural network by hand,
without gradient descent. On tabular data, recent work finds that such networks are competitive with fitted
learners, but it evaluates them on public benchmarks that the LLM may have memorised, so it cannot tell domain
knowledge from recognition of the dataset. We test WSP on \num{n-tasks} binary classification tasks built from data
recorded \emph{after} the model's training cutoff (July--November 2026), each in a named version and in a blind
version with scrambled, anonymous columns, plus a negative control. With 32 training rows, Claude Opus~5.5 writes
networks whose ROC AUC is \num{wsp-named-blind-absmean} higher with names than without, on
\num{wsp-named-blind-wins} tasks (Wilcoxon $p=\num{wsp-named-blind-p}$; \num{wsp-named-blind-pholm} after Holm
correction over all \num{n-comparisons} comparisons we report). Two other ways of using the same LLM show the same
gain from names, and the negative control stays at chance: the knowledge carried by the description helps even when
memorisation is impossible. The written networks are level with TabPFN~v2. The same LLM predicting the test rows
directly does better, on \num{direct-wsp-wins} tasks (\num{direct-wsp-mean} AUC). Two simpler designs that also keep
the LLM out of inference are level with WSP: LLM-written rules weighed by a logistic regression (FeatLLM-style,
\num{featllm-wsp-mean}) and a logistic regression trained on 200 rows labelled by the LLM
(\num{distill-wsp-mean}), both at or below WSP's cost. On this evidence, hand-written weights are a sound but not a
superior way to compile an LLM's knowledge into a small offline model. Code,
data, every written network and all agent transcripts are released.
\end{abstract}

\section{Introduction}

Weight-space programming (WSP) is the name given by \citet{takehi2026sparks} to an LLM reading or writing the raw
weights of another neural network directly, as if they were code. For tabular prediction, the idea is attractive: an
LLM that knows the domain could write a small network that encodes that knowledge, and the network would then run
without the LLM, the training data or a GPU. \citet{zenkner2026corewsp} (CoreWSP) show that Claude Opus~5.5, working
as an agent under a contract that forbids fitting, writes sparse ReLU networks that are level with an EBM, a tuned
RealMLP and default CatBoost on the 30 binary tasks of TabArena~\citep{erickson2025tabarena}.

Public benchmarks, however, cannot say where that accuracy comes from. LLMs have seen many popular tables during
pre-training~\citep{bordt2024elephants}, and an agent that recognises a dataset can write down what it remembers about
it. CoreWSP anonymised the columns as a check, but the agent still recognised the domain in 27 of 36 anonymised runs,
and the authors list a study on fresh data, with and without column names, as the way to ``separate domain knowledge
from recognition''~\citep{zenkner2026corewsp}. Our own pilot on three famous datasets (Section~\ref{sec:pilot}) hit
the same wall: with renamed columns, the agent wrote ``The features map to the Pima diabetes set''.

This paper runs that study on real data. We build \num{n-tasks} binary classification tasks (weather, air quality,
sea state, river discharge, earthquakes and Hacker News) plus a negative control (next-day exchange-rate direction),
every row dated between 1 July and 30 November 2026, after the model's training cutoff of June 2026, and none of them
a published dataset. Each task is run with its natural-language description and named columns, and again
\emph{blind}: shuffled, unnamed columns under a random affine map, opaque class labels, no description. With
memorisation of the rows ruled out, the difference between named and blind is the value of domain knowledge.

We ask three questions:
\begin{enumerate}
\item Does domain knowledge help WSP when the data cannot have been memorised? \emph{Yes}: with 32 training rows,
named networks beat their blind twins on \num{wsp-named-blind-wins} tasks by \num{wsp-named-blind-absmean} AUC on
average, while the negative control stays at chance.
\item Is the written network a good way to use that knowledge? It is level with TabPFN~v2 (difference
\num{wsp-tabpfn-mean}, not significant) and ahead of a random forest on \num{wsp-rf-wins} tasks (not significant
after correction). But the same LLM predicting the rows directly is
better on \num{direct-wsp-wins} tasks, by \num{direct-wsp-absmean} AUC. Writing knowledge into a 32-row network loses
part of it.
\item What else keeps the LLM out of inference? An LLM-written rule set weighed by logistic regression, in the spirit
of FeatLLM~\citep{han2024featllm}, and a small student trained on the LLM's own
predictions~\citep{hinton2015distilling} are both level with WSP, at or below its cost (Section~\ref{sec:offline}).
\end{enumerate}

The answer is not a new state of the art, and we do not claim one. It is a controlled measurement of where the
accuracy of LLM-written tabular networks comes from and of what it costs to keep the LLM out of the prediction loop.
All data, code, written networks and agent transcripts are released, and every number in this paper is generated
from the result files by a script.

\section{Related work}

\paragraph{Weight-space programming.} \citet{takehi2026sparks} introduced the term and showed frontier LLMs
reading networks' raw weights and writing small game-playing networks from scratch, with no gradient training. Benchmarks followed, among them
WeightBench~\citep{marasini2026weightbench}, as did warnings: \citet{ahmed2026memorization} finds that the model's
semantic judgements about a network lean on familiar datasets, naming CIFAR-10 for networks trained on other data.
For tabular data, \citet{garridomerchan2026zeroshot} has an LLM write every weight as a literal number from a dataset
shown in full; \citet{hoo2026weights} have an LLM program a tabular foundation model; \citet{yuan2026biowsp} write
biomedical predictors from task cards without training examples; and CoreWSP~\citep{zenkner2026corewsp} is the
closest work to ours, with the same model and the same agentic setting, evaluated on TabArena. Long before LLMs,
knowledge-based artificial neural networks compiled symbolic rules into network weights and then refined them by
training~\citep{towell1994kbann}.

\paragraph{LLMs as tabular predictors.} TabLLM~\citep{hegselmann2023tabllm} serialises rows into text and
classifies them with a language model; our ``LLM direct'' baseline belongs to this family, with a far larger model
and no fine-tuning. TabLens~\citep{grushina2026tablens} studies zero- and few-shot LLM classification on label-scarce
tables. \citet{bordt2024elephants} show that LLMs have memorised many popular tabular datasets, which is why we use
post-cutoff data.

\paragraph{LLM knowledge without the LLM at inference.} CAAFE~\citep{hollmann2023caafe} has an LLM write feature
code that a standard learner then uses; \citet{kuken2024simple} find that LLMs propose mostly simple features.
FeatLLM~\citep{han2024featllm} asks the LLM for class rules from a few examples, turns them into binary features and
weighs them with a linear model, so prediction needs no LLM call; \citet{qiu2026prompts} organise LLM rules into
decision trees. These are WSP's most direct rivals for the ``pay once, predict for free'' niche, and we compare with
a FeatLLM-style variant. Knowledge distillation~\citep{hinton2015distilling} is the other obvious route: label data
with the expensive model and train a cheap one.

\section{Method: writing a tabular network}
\label{sec:method}

Our WSP implementation, \texttt{wspml}, wraps the agent loop behind a scikit-learn-style
estimator~\citep{pedregosa2011sklearn}.

\paragraph{Brief.} The training split is summarised in a Markdown brief: column types and quantiles,
class-conditional means, class shares per category, correlated pairs, example rows, and the user's description.
Preprocessing is fixed and part of the model: median imputation and z-scores for numeric columns, one-hot encoding for
categorical ones.

\paragraph{Brew.} A Claude Code agent (Claude Opus~5.5, reasoning effort \emph{high}) works in an isolated folder that
contains the brief, the training data, a helper library (e.g.\ \texttt{lib.hinge(net, 0, u, "plas", 140, scale=8)}
writes a unit that fires when glucose exceeds 140) and three commands: free descriptive analysis of the training
data, a free validity check of the network, and a \emph{budgeted} evaluation that reports metrics, the confusion
matrix and the worst-scored examples. The agent writes a script that constructs a multilayer perceptron with one or
two hidden layers of at most 64 units, setting each weight on purpose and describing each unit in words. A static
check rejects fitting and optimisation libraries, least-squares solvers, subprocesses and network access; the
scripts run in a sandbox without network. Every evaluated network is snapshotted, and the harness keeps the best one,
so a failed attempt costs only budget.

\paragraph{Small data.} With fewer than 100 training rows, the training rows double as the validation set (holding
out part of 32 rows would waste labels). The agent is allowed 10 evaluations and \$3 per brew. In the post-cutoff
study it used \num{wsp-tries-mean} evaluations on average, and a brew took \num{wsp-minutes-mean} minutes and
\$\num{wsp-cost-mean}. The median network has \num{wsp-params-median} parameters (at most \num{wsp-params-max}).

\paragraph{Contract.} Nothing in the final network comes from gradient descent or any other fitting routine. The
static check cannot rule out an optimiser hand-coded in plain loops, so the transcripts are kept for audit.

\section{Post-cutoff protocol}
\label{sec:protocol}

\begin{table}[t]
\centering\small
\caption{Post-cutoff tasks. Every row is dated 1 July--30 November 2026, after the model's training cutoff; no task
is a published dataset. Tasks are capped at 4,500 rows (random sample, fixed seed). \task{fx\_control} is the negative
control.}
\label{tab:tasks}
\begin{tabular}{llrrl}
\toprule
Task & Source & Rows & Features & Positive class (share) \\
\midrule
\texttt{quake\_felt} & USGS catalogue & 4,500 & 8 & \texttt{not\_felt} (88\%) \\
\texttt{river\_tomorrow} & GloFAS discharge & 2,204 & 10 & \texttt{rising} (26\%) \\
\texttt{pm25\_tomorrow} & Open-Meteo air quality & 4,256 & 12 & \texttt{ok} (53\%) \\
\texttt{gust\_tomorrow} & Open-Meteo weather & 4,228 & 14 & \texttt{windy} (31\%) \\
\texttt{cooldown\_tomorrow} & Open-Meteo weather & 4,228 & 14 & \texttt{not} (84\%) \\
\texttt{ozone\_tomorrow} & Open-Meteo air quality & 4,256 & 10 & \texttt{ok} (59\%) \\
\texttt{hn\_popular} & Hacker News & 4,500 & 9 & \texttt{popular} (20\%) \\
\texttt{rain\_tomorrow} & Open-Meteo weather & 4,228 & 13 & \texttt{rain} (42\%) \\
\texttt{waves\_tomorrow} & Open-Meteo marine & 3,624 & 11 & \texttt{rough} (32\%) \\
\midrule
\texttt{fx\_control} & ECB rates (control) & 2,592 & 6 & \texttt{up} (47\%) \\
\bottomrule
\end{tabular}

\end{table}

\paragraph{Tasks.} Table~\ref{tab:tasks} lists the tasks. Seven are built from Open-Meteo~\citep{zippenfenig2024openmeteo}:
next-day rain, strong gusts, a drop of at least 2\,$^\circ$C in maximum temperature (28 cities), PM2.5 above the WHO
24-hour guideline, ozone above 100\,$\mu$g/m$^3$ (CAMS air quality, 28 cities), significant wave height above
2.5\,m (24 offshore points) and rising river discharge (GloFAS~\citep{harrigan2020glofas}, 24 large rivers). Two
come from other sources: whether anyone reported feeling an earthquake of magnitude $\geq 2.5$ through the USGS
``Did You Feel It?'' system~\citep{usgs_comcat,wald2011dyfi}, and whether a Hacker News story that reached 3 points
went on to reach 20~\citep{hn_algolia}. The negative control, \task{fx\_control}, asks whether the euro will rise
against one of 24 currencies on the next business day, from past returns and volatility (ECB reference
rates~\citep{frankfurter}); no method should beat chance there. Each task comes with a short description of the kind
a practitioner would write.

\paragraph{Named and blind.} The blind version of a task shuffles the columns, renames them \texttt{f1}\dots\texttt{fn},
maps each numeric column through a random affine transformation (random scale and sign, offset in $[-50, 50]$),
replaces category and class labels with random codes, and replaces the description with ``Predict the target from the
features. No other information is available.'' After z-scoring, the blind inputs equal the named ones up to sign, so
the baselines see the same problem in both versions.

\paragraph{Splits.} Each task has five random stratified splits with 32 training rows; every remaining row is test.
Methods see only the training rows; the test rows never reach the agent's folder.

\paragraph{Baselines.} All fitted baselines use the same z-score and one-hot features with default settings, and
none is tuned: logistic regression, random forest~\citep{breiman2001rf} (300 trees),
XGBoost~\citep{chen2016xgboost} (300 rounds) and TabPFN~v2~\citep{hollmann2025tabpfn} (package version 2.0.9, CPU).

\paragraph{LLM direct.} The same model reads the description, the 32 labelled rows and 50 unlabelled test rows per
call, and returns a probability for each test row, with no tools. To bound the cost, it is evaluated on a fixed
random subsample of 200 test rows in splits 0--2, and WSP and TabPFN are rescored on exactly those rows.

\paragraph{Statistics.} The unit of analysis is the task: we average the ROC AUC over a task's splits, because splits of
one task share data and are not independent evidence. Over the \num{n-tasks} real tasks (the control excluded) we
report the mean and median difference, the number of tasks won, a 95\% bootstrap interval over tasks, a two-sided
exact Wilcoxon signed-rank test~\citep{wilcoxon1945}, and Holm's correction~\citep{holm1979} over the
\num{n-comparisons} comparisons of Table~\ref{tab:tests}. The comparisons were fixed when the analysis script was
written, which was after the first results were seen; the correction covers every comparison we report. With
\num{n-tasks} tasks, the smallest attainable two-sided Wilcoxon $p$ is \num{wilcoxon-pmin} (every task favouring the
same method), so no Holm-adjusted $p$ in this family can fall below \num{holm-floor}. We therefore read the evidence
from effect sizes, bootstrap intervals and consistency across methods, and report both $p$-values.

\section{Results}
\label{sec:results}

\begin{table}[t]
\centering\small
\caption{ROC AUC on the full test set (mean over 5 splits, 32 training rows). Bold: best among methods that see the
column names; blind columns are the ablation.\iffeatllm{} FeatLLM-s.: FeatLLM-style rules (Section~\ref{sec:offline}).\fi}
\label{tab:main}
\resizebox{\linewidth}{!}{\begin{tabular}{lrrrrrrrr}
\toprule
Task & WSP & WSP blind & FeatLLM-s. & FeatLLM-s. blind & TabPFN v2 & RF & LogReg & XGBoost \\
\midrule
\texttt{quake\_felt} & \textbf{0.865} & 0.724 & 0.814 & 0.793 & 0.802 & 0.804 & 0.761 & 0.764 \\
\texttt{river\_tomorrow} & \textbf{0.761} & 0.652 & 0.745 & 0.682 & 0.639 & 0.703 & 0.563 & 0.658 \\
\texttt{pm25\_tomorrow} & \textbf{0.933} & 0.875 & 0.927 & 0.915 & 0.917 & 0.923 & 0.891 & 0.886 \\
\texttt{gust\_tomorrow} & 0.705 & 0.662 & 0.709 & 0.677 & \textbf{0.710} & 0.689 & 0.641 & 0.665 \\
\texttt{cooldown\_tomorrow} & 0.613 & 0.577 & \textbf{0.651} & 0.578 & 0.617 & 0.611 & 0.593 & 0.601 \\
\texttt{ozone\_tomorrow} & 0.944 & 0.929 & \textbf{0.946} & 0.929 & 0.937 & 0.919 & 0.907 & 0.910 \\
\texttt{hn\_popular} & \textbf{0.527} & 0.527 & 0.513 & 0.517 & 0.522 & 0.513 & 0.523 & 0.502 \\
\texttt{rain\_tomorrow} & 0.766 & 0.757 & \textbf{0.793} & 0.768 & 0.771 & 0.769 & 0.732 & 0.711 \\
\texttt{waves\_tomorrow} & \textbf{0.932} & 0.924 & 0.913 & 0.917 & 0.910 & 0.905 & 0.905 & 0.862 \\
\midrule
mean (9 tasks) & 0.783 & 0.736 & 0.779 & 0.753 & 0.758 & 0.760 & 0.724 & 0.729 \\
\midrule
\texttt{fx\_control} & 0.496 & 0.519 & 0.503 & 0.521 & 0.501 & \textbf{0.503} & 0.498 & 0.503 \\
\bottomrule
\end{tabular}
}
\end{table}

\begin{table}[t]
\centering\small
\caption{Paired comparisons across the \num{n-tasks} real tasks (task-level mean AUC). $\Delta$ = A $-$ B. Two-sided
exact Wilcoxon signed-rank $p$, then Holm's correction over all rows of this table. ``Same rows'': the 200-row
subsample of splits 0--2. ``Held-out rows'': the test rows outside that subsample.}
\label{tab:tests}
\resizebox{\linewidth}{!}{\begin{tabular}{lrcrrrr}
\toprule
Comparison (A $-$ B) & Mean $\Delta$ & 95\% CI & Median & A wins & $p$ & $p_\text{Holm}$ \\
\midrule
WSP: named $-$ blind & +0.046 & [+0.019, +0.079] & +0.035 & 8/9 & 0.008 & 0.086 \\
WSP $-$ TabPFN v2 & +0.024 & [+0.002, +0.054] & +0.007 & 6/9 & 0.129 & 0.645 \\
WSP $-$ random forest & +0.023 & [+0.010, +0.038] & +0.016 & 8/9 & 0.012 & 0.117 \\
LLM direct: named $-$ blind & +0.059 & [+0.024, +0.094] & +0.050 & 8/9 & 0.027 & 0.191 \\
LLM direct $-$ WSP (same rows) & +0.043 & [+0.020, +0.067] & +0.031 & 9/9 & 0.004 & 0.055 \\
LLM direct $-$ TabPFN v2 (same rows) & +0.067 & [+0.029, +0.113] & +0.044 & 9/9 & 0.004 & 0.055 \\
LLM direct blind $-$ TabPFN v2 blind (same rows) & $-$0.002 & [$-$0.015, +0.010] & +0.002 & 5/9 & 0.734 & 1.000 \\
FeatLLM-s.: named $-$ blind & +0.026 & [+0.011, +0.043] & +0.022 & 7/9 & 0.020 & 0.156 \\
FeatLLM-s. $-$ WSP & $-$0.004 & [$-$0.020, +0.012] & $-$0.006 & 4/9 & 0.652 & 1.000 \\
FeatLLM-s. $-$ TabPFN v2 & +0.020 & [+0.004, +0.044] & +0.009 & 7/9 & 0.055 & 0.328 \\
LLM direct $-$ FeatLLM-s. (same rows) & +0.036 & [+0.015, +0.059] & +0.023 & 8/9 & 0.012 & 0.117 \\
Student LR $-$ WSP (held-out rows) & +0.006 & [$-$0.022, +0.030] & +0.010 & 5/9 & 0.496 & 1.000 \\
Student LR $-$ TabPFN v2 (held-out rows) & +0.031 & [+0.020, +0.042] & +0.038 & 9/9 & 0.004 & 0.055 \\
Student LR $-$ FeatLLM-s. (held-out rows) & +0.006 & [$-$0.018, +0.024] & +0.010 & 7/9 & 0.203 & 0.812 \\
\bottomrule
\end{tabular}
}
\end{table}

\begin{figure}[t]
\centering
\begin{minipage}[t]{0.49\linewidth}\centering
\includegraphics[width=\linewidth]{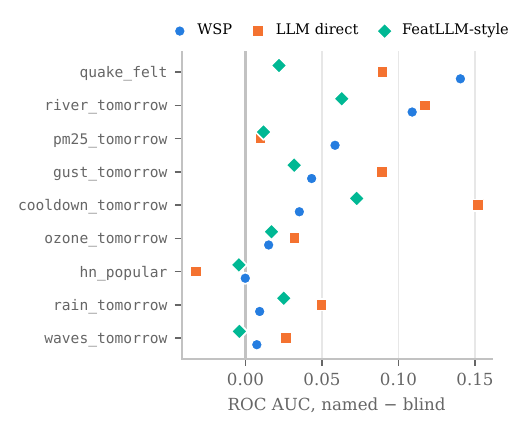}
\caption{Value of domain knowledge per task: ROC AUC with names minus without. Each method is compared with its own
blind run.}
\label{fig:gap}
\end{minipage}\hfill
\begin{minipage}[t]{0.49\linewidth}\centering
\includegraphics[width=\linewidth]{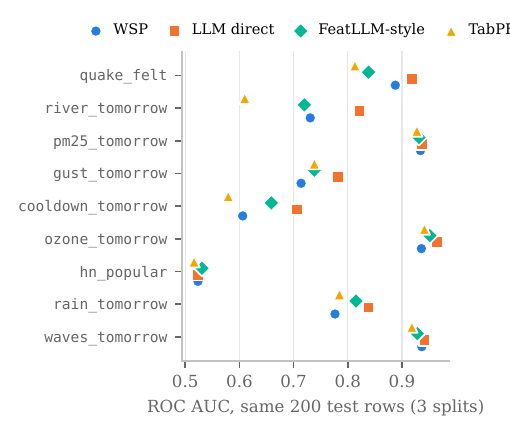}
\caption{ROC AUC of each method on the same 200 test rows per split (named versions).}
\label{fig:same}
\end{minipage}
\end{figure}

\paragraph{Domain knowledge helps without memorisation.} With names and a description, the written networks reach a
higher AUC than their blind twins on \num{wsp-named-blind-wins} tasks (Figure~\ref{fig:gap}, Table~\ref{tab:tests}):
\num{wsp-named-blind-mean} on average (95\% CI \num{wsp-named-blind-lo} to \num{wsp-named-blind-hi};
$p=\num{wsp-named-blind-p}$, Holm-adjusted \num{wsp-named-blind-pholm}). The two other methods that read the same
description show the same pattern with their own blind runs: the LLM predicting directly gains
\num{direct-named-blind-mean} (\num{direct-named-blind-wins} tasks) and the FeatLLM-style rules gain
\num{featllm-named-blind-mean} (\num{featllm-named-blind-wins} tasks); all three bootstrap intervals exclude zero. The gain is largest where the description carries causal structure that 32 rows
cannot reveal: \task{quake\_felt} (\num{wsp-named-blind-quake_felt}; whether anyone feels a quake depends on whether
people live near the epicentre, which latitude and longitude encode only for a reader who knows the map) and
\task{river\_tomorrow} (\num{wsp-named-blind-river_tomorrow}; upstream rain reaches a large river with a delay). Where
the signal is diffuse, or the blind data already show it, the gain is small: \task{waves\_tomorrow}
(\num{wsp-named-blind-waves_tomorrow}), \task{rain\_tomorrow} (\num{wsp-named-blind-rain_tomorrow}) and
\task{hn\_popular} (\num{wsp-named-blind-hn_popular}). The negative control stays at chance with names
(\num{ctrl-wsp}) and without (\num{ctrl-wsp-blind}).

\paragraph{Level with TabPFN v2 and a random forest.} With names, WSP is level with TabPFN~v2 (\num{wsp-tabpfn-mean},
\num{wsp-tabpfn-wins} tasks, Holm-adjusted $p=\num{wsp-tabpfn-pholm}$). It is ahead of the random forest on
\num{wsp-rf-wins} tasks (\num{wsp-rf-mean}; unadjusted $p=\num{wsp-rf-p}$, Holm-adjusted $p=\num{wsp-rf-pholm}$), a
consistent but small edge that does not survive the correction. Without names it has no edge over either
(Table~\ref{tab:main}).

\paragraph{The LLM predicting directly is better.} On the same rows, the LLM that reads the description, the 32
training rows and the test rows beats the written networks on \num{direct-wsp-wins} tasks (Figure~\ref{fig:same}):
\num{direct-wsp-mean} AUC on average (95\% CI \num{direct-wsp-lo} to \num{direct-wsp-hi}; $p=\num{direct-wsp-p}$,
Holm-adjusted \num{direct-wsp-pholm}, the floor of this family). It also beats TabPFN~v2 (\num{direct-tabpfn-mean},
\num{direct-tabpfn-wins} tasks) and the FeatLLM-style rules (\num{direct-featllm-mean}, \num{direct-featllm-wins}
tasks).
Its advantage is semantic: without names, it is level with TabPFN~v2 on the same rows
(\num{directblind-tabpfnblind-mean}, $p=\num{directblind-tabpfnblind-p}$), and its own named-minus-blind gap
(\num{direct-named-blind-mean}) is about as large as WSP's. Writing the knowledge into a network trained on nothing
but 32 rows therefore loses part of what the model knows. On \task{fx\_control}, the direct predictions reach
\num{ctrl-llmdirect} (splits ranging from \num{ctrl-direct-min} to \num{ctrl-direct-max}, 200 rows each). Rows of one
date are correlated, because the euro moves against many currencies at once, so the effective sample is smaller than
600 rows; we read this as noise but did not rerun it at a larger scale.

\section{Keeping the LLM out of inference}
\label{sec:offline}

The LLM-direct baseline needs an LLM call for every batch of predictions (\$\num{direct-cost-per1k} per 1,000 rows
here), sends every row to the model provider, and is not reproducible bit for bit. WSP pays once. Two other designs
also pay once, and we compare them with WSP.

\paragraph{FeatLLM-style rules.} Following FeatLLM~\citep{han2024featllm}, the LLM reads the description and the 32
training rows and writes 4--8 binary rules per class as one Python function; the rules become 0/1 features, and an
L2 logistic regression ($C=1$) is fitted on the 32 rows. Three independent calls, each with the training rows in a
different order, form an ensemble whose probabilities are averaged, at a total cost of \$\num{featllm-cost-mean} per
split\iffeatllm\else{} (in the runs finished so far)\fi, comparable to one brew. This variant differs from the original in three ways: one prompt writes rules and code
together, the weighting is a plain logistic regression, and the ensemble has three members. The generated code runs
in the same sandbox as WSP's scripts. The blind version gets the blind table and description, as for WSP.

\paragraph{Student on the LLM's labels.} The 200 rows labelled by the LLM-direct baseline are paired with their predicted
probabilities and added to the 32 labelled rows (each soft-labelled row enters twice, as positive with weight $p$ and as
negative with weight $1-p$). A logistic regression (the primary student, chosen before any result was seen) and a
random forest are trained on them. These 200 rows then leave the test set: the student and all methods it is compared
with are scored on the remaining test rows (``held-out rows''), which none of them has seen. The student costs what
the 200 direct predictions cost, \$\num{direct-cost-mean} per split.

\begin{table}[t]
\centering\small
\caption{Methods that need no LLM at prediction time, on the held-out test rows (splits 0--2; mean ROC AUC). The
student is trained on 32 labelled rows plus 200 rows labelled by the LLM; those 200 rows are excluded from this test
set for every method.}
\label{tab:rest}
\IfFileExists{generated/tab_rest.tex}{\begin{tabular}{lrrrrr}
\toprule
Task & Student LR & Student RF & WSP & FeatLLM-s. & TabPFN v2 \\
\midrule
\texttt{quake\_felt} & 0.841 & 0.828 & \textbf{0.863} & 0.814 & 0.799 \\
\texttt{river\_tomorrow} & 0.658 & \textbf{0.768} & 0.745 & 0.734 & 0.620 \\
\texttt{pm25\_tomorrow} & 0.925 & 0.925 & \textbf{0.933} & 0.929 & 0.924 \\
\texttt{gust\_tomorrow} & \textbf{0.756} & 0.749 & 0.716 & 0.737 & 0.737 \\
\texttt{cooldown\_tomorrow} & \textbf{0.665} & 0.658 & 0.622 & 0.656 & 0.611 \\
\texttt{ozone\_tomorrow} & \textbf{0.946} & 0.934 & 0.935 & 0.942 & 0.929 \\
\texttt{hn\_popular} & \textbf{0.552} & 0.519 & 0.517 & 0.503 & 0.500 \\
\texttt{rain\_tomorrow} & \textbf{0.801} & 0.789 & 0.757 & 0.793 & 0.762 \\
\texttt{waves\_tomorrow} & 0.937 & 0.921 & \textbf{0.937} & 0.922 & 0.918 \\
\midrule
mean (9 tasks) & 0.787 & 0.788 & 0.781 & 0.781 & 0.756 \\
\midrule
\texttt{fx\_control} & 0.506 & 0.508 & 0.506 & \textbf{0.508} & 0.504 \\
\bottomrule
\end{tabular}
}{\textcolor{red}{tab\_rest.tex missing}}
\end{table}

\begin{table}[t]
\centering\small
\caption{Claude cost per model (API-equivalent dollars reported by the Claude Code CLI) and what runs at prediction
time.}
\label{tab:cost}
\resizebox{\linewidth}{!}{\begin{tabular}{lrll}
\toprule
Method & Claude cost to build & Claude cost to predict & Deployed artefact \\
\midrule
WSP (this work) & \$0.38 & none & MLP weights \\
FeatLLM-style rules + LR & \$0.17 & none & rule code + LR \\
Student on LLM labels (200 rows) & \$0.27 & none & LR or RF \\
LLM direct & -- & \$1.37 per 1{,}000 rows & none (LLM at every call) \\
TabPFN, RF, LogReg, XGBoost & \$0 & none & model (TabPFN also ships the rows) \\
\bottomrule
\end{tabular}
}
\end{table}

\paragraph{The student matches WSP.} On the held-out rows (Table~\ref{tab:rest}), the logistic student reaches a
mean AUC of \num{mean-distill_lrATrest}, against \num{mean-wspATrest} for WSP and \num{mean-tabpfn_v2ATrest} for
TabPFN~v2 (\num{mean-featllmATrest} for the FeatLLM-style rules). It is level with WSP (\num{distill-wsp-mean},
\num{distill-wsp-wins} tasks, $p=\num{distill-wsp-p}$) and with the rules (\num{distill-featllm-mean},
\num{distill-featllm-wins} tasks, $p=\num{distill-featllm-p}$), and, like WSP, ahead of TabPFN~v2 on every task
(\num{distill-tabpfn-mean}, \num{distill-tabpfn-wins} tasks; $p=\num{distill-tabpfn-p}$, Holm-adjusted
\num{distill-tabpfn-pholm}); the random-forest student (\num{mean-distill_rfATrest}) is no different. So a plain distillation of the LLM's direct predictions, at about the
cost of one brew, carries as much of the LLM's knowledge into a model without the LLM as hand-written weights do.

\paragraph{The rules match WSP too.} On the full test sets (Table~\ref{tab:main}), the FeatLLM-style rules reach a
mean AUC of \num{mean-featllm}, against \num{mean-wsp} for WSP and \num{mean-tabpfn_v2} for TabPFN~v2. They are level
with WSP (\num{featllm-wsp-mean}, \num{featllm-wsp-wins} tasks, $p=\num{featllm-wsp-p}$): better on
\task{cooldown\_tomorrow} (\num{featllm-wsp-cooldown_tomorrow}) and \task{rain\_tomorrow}
(\num{featllm-wsp-rain_tomorrow}), worse on \task{quake\_felt} (\num{featllm-wsp-quake_felt}). Their gain from
names (\num{featllm-named-blind-mean}) is about half of WSP's, but their blind version is stronger
(\num{mean-featllm_blind} against \num{mean-wsp_blind}), so the named results end up close. The rules cost
\$\num{featllm-cost-mean} per split against \$\num{wsp-cost-mean} for a brew, and they are as readable as a
written network: each feature is a named condition with a fitted weight. The negative control stays at chance
(\num{ctrl-featllm} named, \num{ctrl-featllm-blind} blind).

\paragraph{What is left for WSP.} Neither alternative is significantly better than WSP, and WSP is not better than
either. What WSP adds is a single network whose every unit is written and described on purpose, and which can serve as
a warm start for gradient training; whether that is worth its slightly higher cost depends on the use.

\section{Public data: recognition, not only knowledge}
\label{sec:pilot}

\begin{table}[t]
\centering\small
\caption{Pilot on famous public datasets, 32 training rows (ROC AUC; 5 splits for named, 3 for the anonymised
versions). \emph{Anon}: renamed columns and classes, no description. \emph{Blind}: as in the post-cutoff study.}
\label{tab:pilot}
\begin{tabular}{lrrrrrr}
\toprule
 & \multicolumn{2}{c}{Named} & \multicolumn{2}{c}{Anon} & \multicolumn{2}{c}{Blind} \\
\cmidrule(lr){2-3}\cmidrule(lr){4-5}\cmidrule(lr){6-7}
Dataset & WSP & TabPFN v2 & WSP & TabPFN v2 & WSP & TabPFN v2 \\
\midrule
\texttt{pima} & 0.836 & 0.814 & 0.833 & 0.812 & 0.789 & 0.813 \\
\texttt{credit\_g} & 0.772 & 0.659 & 0.733 & 0.667 & 0.691 & 0.665 \\
\texttt{blood} & 0.703 & 0.686 & 0.661 & 0.686 & 0.695 & 0.678 \\
\bottomrule
\end{tabular}

\end{table}

Before the post-cutoff study we ran the same protocol on three well-known datasets: Pima Indians diabetes, German credit
and blood transfusion (Table~\ref{tab:pilot}). Named WSP had the best AUC on all three, by a wide margin on credit-g
(\num{pilot-credit_g-wsp} against \num{pilot-credit_g-tabpfn} for TabPFN~v2). Renaming the columns barely hurt on Pima
(\num{pilot-pima-anon-wsp}), and the transcripts show why: the agent recognised the dataset from its values (``The
features map to the Pima diabetes set''), relabelled the blood-transfusion columns as recency, frequency, monetary
value and time, and wrote a ``credit-style scorecard''. Only the blind version removed the advantage on Pima
(\num{pilot-pima-blind-wsp} against \num{pilot-pima-blind-tabpfn}). On public data, anonymising column names does not
separate knowledge from recognition; post-cutoff data does.

\section{Limitations}
\label{sec:limits}

\begin{itemize}
\item \textbf{Few tasks.} Nine real tasks and one control. Effects of a few hundredths of AUC are measured with wide
intervals, and with \num{n-comparisons} comparisons the Holm correction cannot reach $p<0.05$ at all (Section~\ref{sec:protocol}).
\item \textbf{Binary classification only}, ROC AUC only.
\item \textbf{32 training rows only.} We do not know how the gaps change with more rows. CoreWSP evaluates 500 rows and
full training sets~\citep{zenkner2026corewsp}; with more rows, fitted learners and TabPFN have more to work with, and
the value of the description is likely to shrink.
\item \textbf{One LLM} (Claude Opus~5.5, effort \emph{high}), for WSP, the rules and the direct predictions.
\item \textbf{LLM direct on a subsample}: 200 rows in 3 of 5 splits, to bound cost. It also sees 50 unlabelled test
rows per call, a transductive advantage the other methods do not have.
\item \textbf{Random splits, not temporal.} Rows of the same city, river or day appear in training and test.
\item \textbf{``Tomorrow'' features are observed values.} Where a task uses tomorrow's weather as an input (PM2.5,
ozone, waves, river), it is the archived value for that day, not a forecast, although some descriptions say
``forecast''. All methods see the same inputs.
\item \textbf{Post-cutoff rows, not post-cutoff knowledge.} The rows cannot be memorised, but the model knows the
climate of each city and region, which is legitimate domain knowledge and part of what we measure.
\item \textbf{One blinding seed.} The same random affine map and column order are used in every split.
\item \textbf{Old TabPFN in the main comparison.} TabPFN~v2 (package 2.0.9); newer TabPFN models exist.
\end{itemize}

\section{Conclusion}

On data that cannot have been memorised, an LLM writing a small network by hand uses domain knowledge to real
effect: with 32 rows, names and a description raise AUC on \num{wsp-named-blind-wins} tasks, enough to match
TabPFN~v2, and two other ways of using the same LLM show the same gain. The network is not the best way to use that
knowledge: the same LLM predicting the rows directly does better. Nor is it the only way to keep the LLM out of
inference: rules written by the LLM and weighed by a logistic regression, or a student trained on the LLM's
predictions, are as accurate, at or below the same cost. Weight-space programming for small tabular problems is
therefore a sound way to compile what an LLM knows into a model that runs without it, but not, on this evidence, a
better one. Larger studies (more tasks, more training rows, other LLMs) are needed to say whether any of these offline
designs pulls ahead.

\paragraph{Reproducibility.} All code, the post-cutoff data, every written network with its explanation, the results
file, the agent transcripts and the scripts that generate every table, figure and number of this paper are available
at \url{https://github.com/lusob/wsp-automl} and archived on Zenodo, \href{https://doi.org/10.5281/zenodo.25068827}{doi:10.5281/zenodo.25068827}.

\bibliographystyle{plainnat}
\bibliography{refs}

\begin{thebibliography}{29}
\providecommand{\natexlab}[1]{#1}
\providecommand{\url}[1]{\texttt{#1}}
\expandafter\ifx\csname urlstyle\endcsname\relax
  \providecommand{\doi}[1]{doi: #1}\else
  \providecommand{\doi}{doi: \begingroup \urlstyle{rm}\Url}\fi

\bibitem[Ahmed(2026)]{ahmed2026memorization}
Nazmus~Sakib Ahmed.
\newblock Can an {LLM} actually reason and program about neural network's
  weights or is it just memorization on steroids? exploring ``weight-space
  programming'', 2026.

\bibitem[{Algolia}(2026)]{hn_algolia}
{Algolia}.
\newblock Hacker news search {API}.
\newblock \url{https://hn.algolia.com/api}, 2026.
\newblock Accessed December 2026.

\bibitem[Bordt et~al.(2024)Bordt, Nori, and Caruana]{bordt2024elephants}
Sebastian Bordt, Harsha Nori, and Rich Caruana.
\newblock Elephants never forget: Testing language models for memorization of
  tabular data, 2024.

\bibitem[Breiman(2001)]{breiman2001rf}
Leo Breiman.
\newblock Random forests.
\newblock \emph{Machine Learning}, 45\penalty0 (1):\penalty0 5--32, 2001.
\newblock \doi{10.1023/A:1010933404324}.

\bibitem[Chen and Guestrin(2016)]{chen2016xgboost}
Tianqi Chen and Carlos Guestrin.
\newblock {XGBoost}: A scalable tree boosting system.
\newblock In \emph{Proceedings of the 22nd ACM SIGKDD International Conference
  on Knowledge Discovery and Data Mining}, pages 785--794, 2016.
\newblock \doi{10.1145/2939672.2939785}.

\bibitem[Erickson et~al.(2025)Erickson, Purucker, Tschalzev, Holzm{\"u}ller,
  et~al.]{erickson2025tabarena}
Nick Erickson, Lennart Purucker, Andrej Tschalzev, David Holzm{\"u}ller, et~al.
\newblock {TabArena}: A living benchmark for machine learning on tabular data.
\newblock In \emph{Advances in Neural Information Processing Systems, Datasets
  and Benchmarks Track}, 2025.
\newblock arXiv:2506.16791.

\bibitem[Frankfurter()]{frankfurter}
Frankfurter.
\newblock Frankfurter: open-source currency data {API} (european central bank
  reference rates).
\newblock \url{https://frankfurter.dev}, 2026.
\newblock Accessed December 2026.

\bibitem[Garrido-Merch{\'a}n(2026)]{garridomerchan2026zeroshot}
Eduardo~C. Garrido-Merch{\'a}n.
\newblock Zero-shot weight-space programming for prediction and classification
  of target variables in structured datasets, 2026.

\bibitem[Grushina et~al.(2026)Grushina, Kuvshinova, Kostromina, Temirkhanov,
  Mitrovic, and Simakov]{grushina2026tablens}
Daria Grushina, Kseniia Kuvshinova, Alina Kostromina, Aziz Temirkhanov, Mile
  Mitrovic, and Dmitry Simakov.
\newblock Do you even need more data? rethinking {LLM} deployment for
  label-scarce tabular classification with {TabLens}, 2026.

\bibitem[Han et~al.(2024)Han, Yoon, Arik, and Pfister]{han2024featllm}
Sungwon Han, Jinsung Yoon, Sercan~{\"O}. Arik, and Tomas Pfister.
\newblock Large language models can automatically engineer features for
  few-shot tabular learning.
\newblock In \emph{Proceedings of the 41st International Conference on Machine
  Learning (ICML)}, volume 235 of \emph{Proceedings of Machine Learning
  Research}, pages 17454--17479, 2024.

\bibitem[Harrigan et~al.(2020)Harrigan, Zsoter, Alfieri, Prudhomme, Salamon,
  Wetterhall, et~al.]{harrigan2020glofas}
Shaun Harrigan, Ervin Zsoter, Lorenzo Alfieri, Christel Prudhomme, Peter
  Salamon, Fredrik Wetterhall, et~al.
\newblock {GloFAS-ERA5} operational global river discharge reanalysis
  1979--present.
\newblock \emph{Earth System Science Data}, 12\penalty0 (3):\penalty0
  2043--2060, 2020.
\newblock \doi{10.5194/essd-12-2043-2020}.

\bibitem[Hegselmann et~al.(2023)Hegselmann, Buendia, Lang, Agrawal, Jiang, and
  Sontag]{hegselmann2023tabllm}
Stefan Hegselmann, Alejandro Buendia, Hunter Lang, Monica Agrawal, Xiaoyi
  Jiang, and David Sontag.
\newblock {TabLLM}: Few-shot classification of tabular data with large language
  models.
\newblock In \emph{Proceedings of the 26th International Conference on
  Artificial Intelligence and Statistics (AISTATS)}, volume 206 of
  \emph{Proceedings of Machine Learning Research}, pages 5549--5581, 2023.

\bibitem[Hinton et~al.(2015)Hinton, Vinyals, and Dean]{hinton2015distilling}
Geoffrey Hinton, Oriol Vinyals, and Jeff Dean.
\newblock Distilling the knowledge in a neural network, 2015.

\bibitem[Hollmann et~al.(2023)Hollmann, M{\"u}ller, and
  Hutter]{hollmann2023caafe}
Noah Hollmann, Samuel M{\"u}ller, and Frank Hutter.
\newblock Large language models for automated data science: Introducing {CAAFE}
  for context-aware automated feature engineering.
\newblock In \emph{Advances in Neural Information Processing Systems},
  volume~36, pages 44753--44775, 2023.

\bibitem[Hollmann et~al.(2025)Hollmann, M{\"u}ller, Purucker, Krishnakumar,
  K{\"o}rfer, Hoo, Schirrmeister, and Hutter]{hollmann2025tabpfn}
Noah Hollmann, Samuel M{\"u}ller, Lennart Purucker, Arjun Krishnakumar, Max
  K{\"o}rfer, Shi~Bin Hoo, Robin~Tibor Schirrmeister, and Frank Hutter.
\newblock Accurate predictions on small data with a tabular foundation model.
\newblock \emph{Nature}, 637\penalty0 (8045):\penalty0 319--326, 2025.
\newblock \doi{10.1038/s41586-024-08328-6}.

\bibitem[Holm(1979)]{holm1979}
Sture Holm.
\newblock A simple sequentially rejective multiple test procedure.
\newblock \emph{Scandinavian Journal of Statistics}, 6\penalty0 (2):\penalty0
  65--70, 1979.

\bibitem[Hoo et~al.(2026)Hoo, Buehler, Swelam, Hutter, and
  Purucker]{hoo2026weights}
Shi~Bin Hoo, Magnus Buehler, Omar Swelam, Frank Hutter, and Lennart Purucker.
\newblock Weights \& caches: {LLMs} can program tabular foundation models,
  2026.

\bibitem[K{\"u}ken et~al.(2024)K{\"u}ken, Purucker, and
  Hutter]{kuken2024simple}
Jaris K{\"u}ken, Lennart Purucker, and Frank Hutter.
\newblock Large language models engineer too many simple features for tabular
  data, 2024.

\bibitem[Marasini et~al.(2026)Marasini, Khadka, and
  Rahimi]{marasini2026weightbench}
Aayush Marasini, Barsat Khadka, and Nick Rahimi.
\newblock {WeightBench}: Evaluating language models as weight-space
  programmers, 2026.

\bibitem[Pedregosa et~al.(2011)Pedregosa, Varoquaux, Gramfort, Michel,
  et~al.]{pedregosa2011sklearn}
Fabian Pedregosa, Ga{\"e}l Varoquaux, Alexandre Gramfort, Vincent Michel,
  et~al.
\newblock Scikit-learn: Machine learning in {P}ython.
\newblock \emph{Journal of Machine Learning Research}, 12\penalty0
  (85):\penalty0 2825--2830, 2011.

\bibitem[Qiu et~al.(2026)Qiu, Du, Diao, He, and Li]{qiu2026prompts}
Yue Qiu, Zekang Du, Yiqun Diao, Bingsheng He, and Qinbin Li.
\newblock From prompts to trees: Effective {LLM}-guided tree generation for
  few-shot tabular classification, 2026.

\bibitem[Takehi et~al.(2026)Takehi, Teoh, Zhang, and Khattab]{takehi2026sparks}
Rikiya Takehi, Jayden Teoh, Alex Zhang, and Omar Khattab.
\newblock Sparks of weight-space programming: {LLMs} can natively read \& write
  neural network weights.
\newblock Blog post, MIT CSAIL, November 2026.
\newblock URL \url{https://rikiyat.github.io/blog/weight-space-programming/}.

\bibitem[Towell and Shavlik(1994)]{towell1994kbann}
Geoffrey~G. Towell and Jude~W. Shavlik.
\newblock Knowledge-based artificial neural networks.
\newblock \emph{Artificial Intelligence}, 70\penalty0 (1--2):\penalty0
  119--165, 1994.
\newblock \doi{10.1016/0004-3702(94)90105-8}.

\bibitem[{U.S. Geological Survey}(2026)]{usgs_comcat}
{U.S. Geological Survey}.
\newblock {ANSS} comprehensive earthquake catalog ({ComCat}) event web service.
\newblock \url{https://earthquake.usgs.gov/fdsnws/event/1/}, 2026.
\newblock Accessed December 2026.

\bibitem[Wald et~al.(2011)Wald, Quitoriano, Worden, Hopper, and
  Dewey]{wald2011dyfi}
David~J. Wald, Vincent Quitoriano, C.~Bruce Worden, Margaret Hopper, and
  James~W. Dewey.
\newblock {USGS} ``{Did You Feel It?}'' internet-based macroseismic intensity
  maps.
\newblock \emph{Annals of Geophysics}, 54\penalty0 (6), 2011.
\newblock \doi{10.4401/ag-5354}.

\bibitem[Wilcoxon(1945)]{wilcoxon1945}
Frank Wilcoxon.
\newblock Individual comparisons by ranking methods.
\newblock \emph{Biometrics Bulletin}, 1\penalty0 (6):\penalty0 80--83, 1945.
\newblock \doi{10.2307/3001968}.

\bibitem[Yuan et~al.(2026)Yuan, Cao, Wu, Shen, et~al.]{yuan2026biowsp}
Yucheng Yuan, Shuying Cao, Fang Wu, Shuaike Shen, et~al.
\newblock {BioWSP}: {LLM} agents are strong weight-space programmers for
  diverse biomedical {ML} tasks, 2026.

\bibitem[Zenkner et~al.(2026)Zenkner, Bartelt, Herre, and
  Birsan]{zenkner2026corewsp}
Janis Zenkner, Christian Bartelt, Markus Herre, and Mihail Birsan.
\newblock Neural engineering with weight-space programming: Efficient tabular
  predictors built by {LLMs}, 2026.

\bibitem[Zippenfenig(2024)]{zippenfenig2024openmeteo}
Patrick Zippenfenig.
\newblock Open-meteo.com weather {API}, 2024.

\end{thebibliography}

\appendix
\section{Run audit}
\label{app:audit}

We report every deviation found while auditing the runs.
\begin{itemize}
\item \textbf{Brews cut short.} \num{n-superseded-brews} brews of the first run ended with a usage-limit error after
their first evaluations; the harness had kept the best network so far. They were discarded and brewed again. The runner
now stops at the first usage-limit error and records nothing for an unfinished brew. Superseded records are kept in
\texttt{superseded.jsonl}.
\item \textbf{Prior-filled direct predictions.} An early version of the direct baseline replaced unparseable answers
with the training class prior. Three records hit by usage-limit errors were found and rerun before this paper; an audit
that rebuilt every prompt and matched it to the saved sessions found \num{n-superseded-direct} more records in which
the last 50 of 200 rows had been filled this way. They were rerun. Every remaining direct record is reproduced exactly
from the saved model answers.
\item \textbf{Agent isolation.} In the first runs the agent's workspace sat inside the project repository, so the
agent could reach MCP servers from the user's own configuration (a browser, in some runs) and the project's memory
notes. In the \num{n-brews} brews behind
the results, no agent called an MCP tool, read the test data or the validation folder, or, in the blind runs, named
the domain. Two early agents wrote notes about the shell environment to the memory folder. The rerun brews and all
FeatLLM-style calls ran outside the repository, without MCP servers.
\end{itemize}

\end{document}